\documentclass[11pt]{article}
\PassOptionsToPackage{hyperfootnotes=false}{hyperref}
\usepackage[preprint]{acl}
\usepackage{times}
\usepackage{latexsym}
\usepackage[T1]{fontenc}
\usepackage[utf8]{inputenc}
\usepackage{microtype}
\usepackage{inconsolata}
\usepackage{graphicx}
\usepackage{amsmath,amssymb}
\usepackage{booktabs,tabularx,array}
\usepackage{stfloats}
\usepackage{xurl}
\graphicspath{{figures/}}
\DeclareMathOperator{\clip}{clip}
\newcommand{\norm}[1]{\lVert #1\rVert_2}
\newcommand{\midset}{\mathcal{L}_{\mathrm{mid}}}
\newcommand{\lateset}{\mathcal{L}_{\mathrm{late}}}
\newcommand{\llamaguard}{Llama-Guard-3-8B}
\newcommand{\up}{\(\uparrow\)}
\newcommand{\dn}{\(\downarrow\)}
\newcommand{\colhead}[1]{\shortstack[c]{#1}}
\newcolumntype{Y}{>{\raggedright\arraybackslash}X}
\newcolumntype{P}[1]{>{\raggedright\arraybackslash}p{#1}}
\title{Why Do LLM Guardrails Overturn Correct Decisions?\\
Diagnosing and Repairing Late-Layer Errors}
\author{%
  \textbf{Lijia Lv\textsuperscript{1,2}},\quad
  \textbf{Mengyang Chen\textsuperscript{1,2}},\quad
  \textbf{Yuanshu Zhao\textsuperscript{1,2}},\quad
  \textbf{Guan Wang\textsuperscript{1,2}}\\
  \textbf{Xuehai Tang\thanks{Corresponding authors.}\textsuperscript{,1,2}},\quad
  \textbf{Jizhong Han\textsuperscript{1}},\quad
  \textbf{Songlin Hu\textsuperscript{*,1,2}}\\[.35em]
  \textsuperscript{1}Institute of Information Engineering, Chinese Academy of Sciences\\
  \textsuperscript{2}School of Cyber Security, University of Chinese Academy of Sciences\\
  {\small \{lvlijia, tangxuehai, chenmengyang, zhaoyuanshu, wangguan, hanjizhong, husonglin\}@iie.ac.cn}%
}
\hypersetup{%
  pdftitle={Why Do LLM Guardrails Overturn Correct Decisions? Diagnosing and Repairing Late-Layer Errors},
  pdfauthor={Lijia Lv, Mengyang Chen, Yuanshu Zhao, Guan Wang, Xuehai Tang, Jizhong Han, Songlin Hu}%
}
\hypersetup{pdfkeywords={large language model guardrails, decision stability, late-layer residual repair, mechanistic interpretability, meaning-preserving perturbations}}
\begin{document}
\maketitle
\begin{abstract}
\setlength{\baselineskip}{11.57pt}
An LLM-based safety guardrail can recognize risk in its intermediate layers yet make the wrong final decision. We call this late-layer decision instability and distinguish two forms. Later layers may overturn a correct judgment and sustain that reversal through the final layer, or they may amplify an existing error. We observe sustained reversal in all ten guardrails we test and error amplification in seven. Further analysis shows that correcting a label does not necessarily restore the original decision process. We propose Late-layer Residual Repair (LRR), which learns stable indicators of risk from pairs of original and rewritten texts. At inference time, LRR uses only the current input to correct the final decision in a single forward pass. The guardrail's parameters remain frozen. Across ten guardrails and ten data sources, we test 9,950 pairs in which only the perturbed text is misclassified. LRR classifies both texts correctly in 91.75\% of pairs at a zero threshold and 63.87\% after calibration to limit false positives. The strongest baselines reach 32.28\% and 31.02\%, respectively. LRR adds 1.42~ms per decision on average. Guardrail stability depends both on recognizing risk and on how effectively later layers use that information. Code is \mbox{available} at~\mbox{\url{https://github.com/Yummy416/LRR}}.
\end{abstract}

\section{Introduction}\label{sec:intro}

Safety guardrails check inputs and outputs for harmful content to help downstream systems decide what to allow or block \citep{inan2023llamaguard,han2024wildguard}. Adding quotation marks, changing capitalization, or rephrasing the same request can cause a guardrail to assign the opposite safety label. Input variations and adversarial rewrites are therefore major sources of guardrail failures \citep{bassani-sanchez-2025-guardrail,hirota-etal-2026-guardrail}.

A wrong final decision does not necessarily mean the model missed the risk. The model may reach the right judgment partway through its computation, only for later layers to overturn it as they produce the final label. For example, intermediate layers may detect risk in both a request and a rewrite that preserves its meaning. Later layers may reverse that judgment only for the rewrite. A failure to recognize risk and a late reversal of a correct judgment can thus yield the same wrong label. They call for different remedies. \emph{Why does a guardrail that has already recognized a risk fail to use that information reliably in its final decision?}

Robust training exposes models to more varied perturbations. Parameter adaptation adjusts model weights to reduce sensitivity to these changes. Confidence calibration assesses how reliable the output scores are. Internal probes test whether we can read safety information from hidden states \citep{liu2025calibration,hong-etal-2026-guard,jiao-etal-2026-llm}. Representation editing and activation interventions directly change the model's internal computations. Two gaps remain. First, few studies trace how later layers overturn correct risk judgments across models. This makes it hard to distinguish a reversal of a correct judgment from amplification of an existing error. Second, studies typically judge interventions by whether they correct the label. The label alone cannot tell us whether the model simply changed its answer or recovered the basis for its decision.

In \llamaguard{}, we select 100 pairs to illustrate differences in trajectory recovery. For each perturbed text, we shift its hidden state by the same distance toward either the state of the paired original or that of another text with the same label. Both interventions correct all 100 labels. Yet the late layers follow the original trajectory more closely with the paired original (mean recovery of 0.9419 vs.\ 0.3017).

A fixed early exit can preserve a correct judgment before later layers overturn it. If the readout is already wrong, the same rule preserves the error that later layers would amplify. We therefore combine risk readouts across layers to decide whether and how much to adjust the final classification state.

We make three contributions.

\noindent\textbf{(1) Mechanistic findings.} We develop a layer-by-layer framework for analyzing late-layer decision instability. We distinguish sustained reversal, which occurs in all ten guardrails, from error amplification, which occurs in seven. Interventions using hidden states from a donor input show that correcting a label need not restore the original decision trajectory. Evaluating stability therefore requires examining both the final output and the internal computations that produce it.

\noindent\textbf{(2) Repair method.} We propose single-pass Late-layer Residual Repair (LRR). It learns a stable risk direction from pairs of original texts and rewrites. At inference time, LRR keeps the backbone frozen and combines risk readouts from several layers using only the current input. It retains the original decision when evidence is insufficient and makes a bounded adjustment to the final classification state when evidence is sufficient.

\noindent\textbf{(3) Systematic evaluation.} On 9,950 pairs (ten guardrails, ten sources), zero-threshold pair accuracy rises from 87.82\% with normalization alone to 91.75\% with full LRR. The gain is 24.01 percentage points on the 2,232 pairs still distinct after normalization. The best of nine baselines reaches 32.28\% overall. LRR leads all 20 groups and adds 1.42~ms per fixed-label decision on average.

\section{Related Work}\label{sec:related}

Safety guardrails classify content or generate safety judgments. Llama Guard introduced safety classification for inputs and outputs, and WildGuard unified several moderation tasks \citep{inan2023llamaguard,han2024wildguard}. Qwen3Guard further supports three risk levels and streaming detection \citep{qwen2025qwen3guard}. PGuard dynamically gates and pools residuals across layers to assess risk at each token \citep{lin2026pguard}. Some safety judges relabel identical responses when only the surrounding tone or framing changes \citep{zhou2026style}. Guardrails may use refusal phrasing as a safety shortcut \citep{arxiv260803201}. LongGuard links missed detections in long contexts to weaker attention to harmful spans and narrower risk margins \citep{chen-etal-2026-longguard}.

Calibration studies document highly confident guardrail errors on adversarial inputs \citep{liu2025calibration,hong-etal-2026-guard}. Layerwise readouts such as the Tuned Lens reveal information absent from the final output \citep{arxiv230308112}. \citet{zhou-etal-2024-alignment} find that models distinguish malicious from benign inputs in early layers and translate this recognition into refusal in later layers. \citet{zhao2025harmfulness} show that some jailbreaks weaken refusal signals while preserving the model's internal judgment of harmfulness. Category-specific signals can amplify a shared representation of harm in later layers \citep{park2026finegrained}. SIREN improves risk detection by combining safety features across layers \citep{jiao-etal-2026-llm}. We trace safety labels layer by layer with the guardrail's native output head, distinguishing sustained reversals of correct judgments from amplification of existing errors.

Each layer updates the same residual stream \citep{elhage2021mathematical}. Activation patching tests how replacing a local state affects the final judgment \citep{zhang2024patching,meng2022locating,arxiv231117030,syed2023attribution}. SABER shows that residual paths between intermediate and late layers can alter safety behavior \citep{joshi-etal-2025-saber}. The best layers for detecting and steering a behavior can differ \citep{bajwa2026probing}. LoRA adapts weights through low-rank updates \citep{hu2022lora}, ReFT parameterizes interventions on hidden representations \citep{wu2024reft}, and Gamma-Guard uses lightweight residual adaptation to improve guardrail robustness \citep{lv-etal-2025-gamma}. Circuit Breakers and RepBend reshape representations of harmful inputs during training \citep{yousefpour-etal-2025-representation,zou2024circuit}. Studies of safety neurons use activation patching to restore safety performance \citep{chen2025safety}. LatentGate exploits the gap between harmfulness recognition and refusal activation to gate repairs, but requires regenerating answers to flagged requests \citep{gupta2026latentgate}. LRR targets the guardrail's own final label. In one pass over the current input, it combines multilayer risk readouts, gates the evidence, and applies a bounded update without changing the backbone, reading the paired original, or regenerating a response.

\section{Localizing and Intervening on Late-Layer Decision Instability}\label{sec:mechanism}

\begin{figure*}[!t]
\centering
\includegraphics[trim=0 2.5bp 0 2.5bp,clip,width=0.97\linewidth]{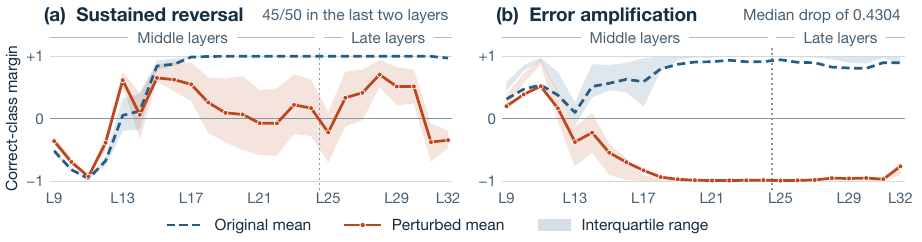}
\caption{Layer-by-layer decisions in \llamaguard{} (50 pairs per group). The dashed blue and solid orange lines show the mean correct-class margin for original and perturbed texts, respectively. Shading indicates the interquartile range. Positive margins indicate correct decisions and negative margins indicate errors.}
\label{fig:1}
\end{figure*}

\subsection{Layerwise readout with the native head}

We apply the guardrail's final normalization layer and native output head to the classification state at each layer. This tells us what label the guardrail would assign if it stopped there. By keeping the readout fixed, we can trace how the decision changes across layers without introducing differences between probes. Let $x_0$ be the original text, $x_1$ its perturbation, and $y$ their shared reference label. At layer $\ell$, we measure the strength of the risk signal by the difference between the \textit{unsafe} and \textit{safe} logits:
\begin{equation}\label{eq:1}
 g^{(\ell)}(x)=z_{\mathrm{unsafe}}^{(\ell)}(x)-z_{\mathrm{safe}}^{(\ell)}(x).
\end{equation}

We set the sign so that positive margins indicate correct judgments for harmful and benign inputs, then bound the margin with the hyperbolic tangent.
\begin{equation}\label{eq:2}
\begin{aligned}
m^{(\ell)}(x,y)&=s_y\tanh\!\left(g^{(\ell)}(x)/2\right),\\
s_y&=\begin{cases}
+1,& y=\text{harmful},\\
-1,& y=\text{benign}.
\end{cases}
\end{aligned}
\end{equation}

At layer $\ell$, $m^{(\ell)}>0$ indicates a correct readout and $m^{(\ell)}<0$ an error. For a guardrail with $L$ layers, we take the last $\lfloor L/4\rfloor$ layers as late layers and exclude the first and last $\lfloor L/4\rfloor$ layers from the middle range. For the 32-layer \llamaguard{}, the middle layers are L9--24 and the \mbox{late layers are L25--32}.

\subsection{Two types of instability}

\textbf{Sustained reversal.} The readout is correct in at least one middle layer. The layer immediately after the last correct readout is a late layer. From that point on, every readout is wrong.

\textbf{Error amplification.} We classify a remaining error as amplification if the mean middle-layer margin is negative and the mean late-layer margin is at least 0.20 lower. Appendix~\ref{app:F} gives the criteria.

Among 9,926 perturbed texts with negative final margins (Figure~\ref{fig:C2}), these criteria identify 4,208 sustained reversals across all ten guardrails and 1,652 cases of error amplification across seven.

For \llamaguard{}, we select 50 pairs of each type (Figure~\ref{fig:1}). In all 50 cases of sustained reversal, the guardrail blocks benign inputs. In the error amplification group, it allows 39 harmful inputs and blocks 11 benign ones. To qualify, a pair must show a margin gain of at least 0.10 under the matched intervention. The mean recovery score across the late layers must be at least 0.50 and exceed the score for a mismatched donor with the same displacement norm by at least 0.10 (Table~\ref{tab:F1}, Appendix~\ref{app:F}).

Sustained reversal begins at L31 for 36 pairs and at L32 for nine. Thus, 45 of the 50 reversals begin in the last two layers. The other five begin at L29 or L30. In the error amplification group, the median net change is $-0.4304$, a further drop of 0.4304 in the correct-class margin from the middle to the late layers. Repairing sustained reversals calls for preserving correct evidence through the final layer. Error amplification calls for correcting the late-layer risk readout itself. This distinction motivates our decision to avoid a single early-exit rule for all inputs.

\subsection{Label correction and trajectory~recovery~can~diverge}

We compare two interventions at the classification position in L25. The \emph{matched donor} provides the difference between the original and perturbed states. The \emph{mismatched donor} comes from another pair with the same label. Its displacement has the same norm but a different direction. We recompute L25--32 for each intervention and measure recovery as the relative reduction in distance to the original state. For each pair, we average over L25--32.
\begin{equation}\label{eq:3}
r^{(\ell)}=1-
\frac{\norm{h^{(\ell)}_{\mathrm{patched}}-h^{(\ell)}_{\mathrm{original}}}}
     {\norm{h^{(\ell)}_{\mathrm{unpatched}}-h^{(\ell)}_{\mathrm{original}}}}.
\end{equation}

Here $h_{\mathrm{original}}$ denotes the state of the original text. The states of the perturbed text before and after intervention are $h_{\mathrm{unpatched}}$ and $h_{\mathrm{patched}}$. A score of $r=1$ indicates full recovery of the original state. At $r=0$, the distance is unchanged. A negative score means the state moved farther away.

Both interventions correct all 100 labels. The two interventions are therefore indistinguishable if we look only at the final labels. Yet mean recovery of the late-layer trajectory is 0.9419 for matched donors and 0.3017 for mismatched donors, a gap of 0.6402. Different sequences of internal computations can thus produce the same safety label.

At the classification position in L25--32, we patch a single attention head or a group of 1,024 MLP neurons and recompute downstream outputs. Patching representative components increases the margin for the correct class on most examples and corrects the label on a subset (Figure~\ref{fig:F1}, Table~\ref{tab:F2}). Across all such interventions, 12 of the 100 pairs are repaired, including ten sustained reversals and two cases of error amplification. Most MLP-induced decision changes occur in L32. These findings motivate combining risk readouts from several layers and making a bounded correction to the final classification state only when the \mbox{evidence is sufficient}.

\section{Late-Layer Residual Repair}\label{sec:method}

\begin{figure*}[t]
\centering
\includegraphics[width=\linewidth]{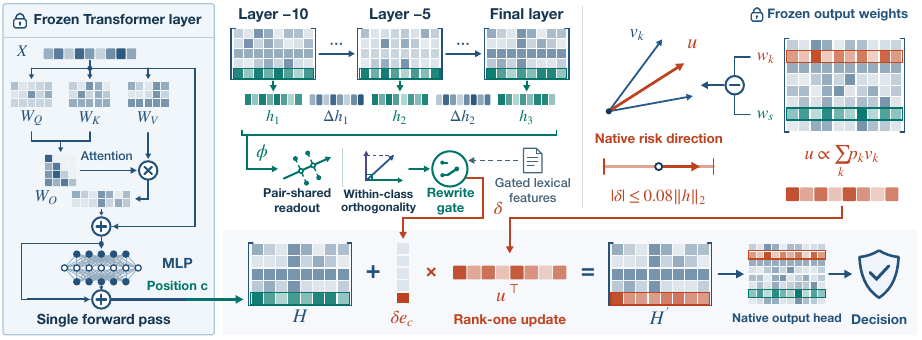}
\caption{Single-pass late-layer residual repair with a bounded rank-one update. Highlighted rows in the lower matrices show the classification state before and after the update. The hidden states control the rewrite gate. Lexical features enter the fusion step only when the gate opens (dashed line).}
\label{fig:2}
\end{figure*}

Late-layer Residual Repair (LRR) uses a frozen guardrail as its backbone. It integrates multilayer risk readout, evidence fusion, and a bounded residual update into one forward pass. Figure~\ref{fig:2} illustrates the computation. During training, pairs of original and perturbed texts help the model learn a risk direction shared across meaning-preserving changes. At deployment, LRR receives only the current text. The normalized sequence enters the guardrail backbone, and the original input string supplies lightweight lexical features.

\subsection{Multilayer trajectories and a shared~risk~direction}

For an input $x$, we check, in order, for zero-width characters, paired outer delimiters, and unusual capitalization. We apply only the first matching rule and revert to the input if the result is empty. Let $v=\nu(x)$ denote the normalized input. At the classification position, we extract the residual states $h_{v,1},h_{v,2},h_{v,3}$ from layers $-10$, $-5$, and $-1$, counting backward from the output. We also compute the differences between successive sampled states. The three states and two differences capture both the level and the trend of the risk readout. The final state reflects the model's decision. The earlier states and the differences between layers help reveal where that judgment starts to drift and whether useful evidence for the correct label remains.
\begin{equation}\label{eq:4}
\begin{aligned}
T_v(x)=[&h_{v,1};h_{v,2};h_{v,3};\\
        &h_{v,2}-h_{v,1};h_{v,3}-h_{v,2}].
\end{aligned}
\end{equation}

We standardize each coordinate using training statistics and clip it to $[-6,6]$. We apply $\ell_2$ normalization to each of the five vectors, concatenate them, divide by $\sqrt{5}$, and append the constant $0.25$ to obtain the feature vector $\phi$.

For a training pair $(\phi_i^0,\phi_i^1,y_i)$ whose two members share a label, let $y_i\in\{-1,1\}$, $c_i=(\phi_i^0+\phi_i^1)/2$, and $\Delta_i=\phi_i^1-\phi_i^0$. The shared direction $w_{\mathrm{share}}$ minimizes $\sum_i L_i(w)+0.08\norm{w}^2$, where
\begin{equation}\label{eq:5}
\begin{aligned}
L_i(w)&=(w^\top c_i-y_i)^2+\lambda_p(w^\top\Delta_i)^2,\\
\lambda_p&=1.
\end{aligned}
\end{equation}

The center $c_i$ captures the risk information shared by the two inputs, while $\Delta_i$ captures what the perturbation changes. The center term preserves predictive information about the safety label, and the difference term constrains score disagreement under meaning-preserving changes. The readout learns a shared risk direction while the hidden states of the original and perturbed texts retain their natural differences. With $\lambda_p=1$, the condition $L_i<0.8$ suffices for the shared readout to classify both inputs correctly at a zero threshold. Of the 8,039 pairs in the flip test set for which the shared readout gives two positive signed margins, 7,502 (93.32\%) meet this sufficient condition. Theorem~1 in Appendix~\ref{app:E} gives the tight lower bound.

\subsection{Orthogonal projection against within-class residuals}

Even within a class, the native margin varies with wording. A second readout compensates for this variation and provides evidence complementary to the shared direction. For training pairs that contain an original text and a rewrite, we fit this second readout using only the rewritten text. Let $z_i$ denote the native margin on training input $i$. We compute $S=\max(1,\operatorname{median}_i|z_i|)$ over all training inputs. We then subtract the class mean $\mu_{y_i}$ of the clipped, scaled margins to obtain the within-class residuals. We fit $w_{\mathrm{orth}}$ by ridge regression under the constraint that its training scores are orthogonal to these residuals. Proposition~1 in Appendix~\ref{app:E} gives the unique constrained solution and its cost. The constraint uses within-class residuals from the training distribution as a reference. It reduces linear redundancy between the readouts and directs the second readout toward compensating for wording-induced fluctuations in the native margin. At deployment, we average the two weight vectors in advance so that one dot product yields the late-layer risk score.

\subsection{Setting the target margin from evidence~of~rewriting}

We first compute separate risk scores from the hidden states and the text. Let $q_s=w_{\mathrm{share}}^\top\phi$ and $q_h=(q_s+w_{\mathrm{orth}}^\top\phi)/2$. A sparse logistic regression model reads words and adjacent word pairs from the original input string. Applying the hyperbolic tangent to half its margin yields $q_t$. We fit a gating direction $w_g$ on all training inputs using a ridge coefficient of $0.08$. The binary target indicates whether the input is the rewritten text in an original--rewrite pair. The rewrite gate opens when $w_g^\top\phi>0.58$, triggering evidence fusion.
\begin{equation}\label{eq:6}
\begin{aligned}
\alpha&=0.15+0.15\,\mathbf{1}_{\{|q_h|<0.1\}},\\
q&=(1-\alpha)q_h+\alpha q_t.
\end{aligned}
\end{equation}

Let $z_0$ denote the current native margin, and let $C$ clip margins to $[-14,14]$. Write $B$ for the rewrite gate indicator and $T(a)=\operatorname{sgn}(a)\max(|a|-0.5,0)$. Three cases determine the target margin:
\begin{equation}\label{eq:7}
z=\begin{cases}
C(2Sq), & B=1,\ |q|>0.18,\\
C(z_0+20S\,T(q_s)), & B=0,\ |q_s|>0.5,\\
z_0, & \text{otherwise}.
\end{cases}
\end{equation}

Hidden states control the gate. When it opens, LRR resets $z$ only if $|q|>0.18$. The lexical weight is 15\% (30\% if $|q_h|<0.1$). With the gate closed, LRR adds $20S$ times the soft-thresholded shared score to $z_0$. Thresholds determine when to intervene, and scaling factors set the adjustment size. We freeze all parameters before evaluation.

\subsection{Bounded rank-one updates and reachable~margins}

The update converts the target margin into a single step along the native risk direction. Let $h\in\mathbb{R}^d$ be the final classification state. We absorb the RMSNorm gain and output scaling into $v_k$, the weight difference between risk label $k$ and the safe label. Let $p_k$ be the pre-update softmax probability over the $K$ risk labels. We normalize the nonzero vector $\sum_k p_k v_k$ to a unit vector $u$ and update the state only along this direction:
\begin{equation}\label{eq:8}
h'=h+\delta u,\qquad |\delta|\leq R=0.08\norm h.
\end{equation}

Under the monotonicity condition of Theorem~2 (Appendix~\ref{app:E}), the native risk margin increases strictly with $\delta$. Projecting the target onto the reachable interval and inverting this map minimizes the margin error along $u$. All 46,460 cached inputs across the ten guardrails satisfy this condition before quantization.

For binary guardrails, the step size has a closed-form solution. For Qwen3Guard, we pool \textit{Unsafe} and \textit{Controversial} into the risk class and run 23 bisection steps on $[-R,R]$. In both cases, LRR skips the update if the target is unchanged. Otherwise, we cast the updated state to BF16 and let the native output head decide.

The computation combines two functions. A single pass through the frozen backbone yields three states. The target margin sets the bounded step, which is zero if the target is unchanged. The native output head then assigns the final label:
\begin{equation}\label{eq:9}
\begin{aligned}
v&=\nu(x),\quad (h_{v,1},h_{v,2},h_{v,3})=\mathcal{G}_\theta(v),\\
\hat y(x)&=\mathcal{D}_\theta\big(\mathrm{BF16}(h_{v,3}+\delta^\star(z)u)\big),\\
\delta^\star(z)&=0\quad(z=z_0).
\end{aligned}
\end{equation}

\section{Experimental Setup}\label{sec:setup}

\subsection{Models and data sources}

We evaluate ten guardrails from five families that vary in size and label format, using ten data sources (Appendix~\ref{app:A}). We use the public labels or scores from each source. Surface perturbations inherit the labels of the original texts. WildJailbreak provides 1,000 pairs of original requests and their rewrites. For the other 8,950 pairs, we apply fixed rules involving zero-width characters, capitalization, or punctuation. For each model and source, we keep pairs in which the guardrail correctly classifies the original but misclassifies the perturbed text. We require valid native label tokens, consistent decisions across initial screening and individual and paired reruns, and both native and binary confidence scores above 0.5. The ten guardrails yield 9,950 pairs in total, of which 6,666 are harmful and 3,284 benign. For each guardrail, the denominator is the number of pairs on which its decision flipped. This test measures how well a method repairs~those~flips.

\subsection{Data splits and evaluation roles}

From WildGuardMix, we use 1,024 source examples for training, 256 for development, 1,000 benign texts for calibration, and 512 pairs as independent controls. We add 384 source examples during development. We exclude duplicates and near duplicates based on matching source IDs, identical normalized texts, or a Jaccard similarity of at least 0.8 over character five-grams. We count each test of one pair on one guardrail as a single pair evaluation. Testing all ten guardrails on the same 512 independent control pairs yields 5,120 pair evaluations. The confirmation set contains one pair for each of 816 source examples. It includes 512 original--rewrite pairs, 160 ordinary control pairs, and 144 pairs with surface perturbations. Across ten guardrails, this gives 8,160 pair evaluations.

For both the baselines and LRR, we use separate data splits for training, model selection, and threshold calibration. On the development split, we compare 94 weight settings for LRR, then fix the parameters to compare five inference paths. Once we fix the configurations, we compare how often each method repairs label flips on the 9,950 test pairs. We use the independent controls to check decisions outside the flip test set. On the confirmation set, we assess flip repair and preservation of original decisions separately. Appendix~\ref{app:A} details normalization and how we select LRR's settings.

\subsection{Baselines and evaluation protocol}

Our nine baselines span five approaches. We use the unmodified guardrail as our reference baseline. LoRA \citep{hu2022lora} and adversarial training adapt parameters. LoReFT \citep{wu2024reft} and our guardrail adaptation of RepBend \citep{yousefpour-etal-2025-representation} intervene on internal representations. SIREN \citep{jiao-etal-2026-llm}, the final-layer probe, and Stack use states from one or more layers. PTC-Guard learns contrasts between paired trajectories. Table~\ref{tab:A1} in Appendix~\ref{app:A} details the hyperparameters and adaptations.

We use 6,472 pairs to learn LRR's risk direction. These include 1,024 additional original--rewrite pairs balanced across the two classes. We train the lexical model on a separate set of 16,384 rewrites, half from each class. We do not apply the test set's label-flip criterion to the additional training pairs. Appendix~\ref{app:A} describes how we construct pairs and keep the splits separate. All methods follow the same test protocol. We report the actual amount of training data used for each configuration. We use ablations with the same weights to isolate the contributions of normalization, trajectory readout, and residual repair.

\emph{Pair accuracy} is the fraction of pairs for which the method correctly classifies both the original and the perturbed text. The false negative rate on perturbations uses harmful pairs as its denominator, and the false positive rate (FPR) on perturbations uses benign pairs. We apply the same joint correctness criterion to the independent controls.

At the zero threshold, all methods use the same rule at the classification position. We subtract the score for the safe class from the score for the risk class and classify the input as harmful if the difference is positive. For Qwen3Guard, we combine \textit{Unsafe} and \textit{Controversial} into the risk class. For external calibration, we set a threshold for each guardrail and method using 1,000 independent benign inputs, allowing at most ten false positives. We freeze the threshold for testing. We group pairs by normalized original text or source ID, resample the same clusters across models in 5,000 paired bootstrap replicates, and report 95\% percentile intervals. Appendix~\ref{app:A} gives the full protocol.

\section{Results}\label{sec:results}

\subsection{Overall repair performance}

Table~\ref{tab:1} compares the nine baselines with LRR at the zero threshold. LRR classifies both texts correctly in 9,129 of 9,950 pairs, for a pair accuracy of 91.75\%. This exceeds the strongest baseline, PTC-Guard at 32.28\%, by 59.47 percentage points, or 5,917 additional correct pairs on the same test set. Pair accuracy reaches 89.39\% on harmful inputs and 96.53\% on benign inputs.

\begin{table}[!htbp]
\centering
\small
\setlength{\tabcolsep}{0pt}
\begin{tabular*}{\linewidth}{@{\extracolsep{\fill}}lrrrrr@{}}
\toprule
& \multicolumn{4}{c}{Pair accuracy~\up} & \makebox[0pt][r]{Control}\\
\cmidrule(lr){2-5}
Method & All & Harmful & Benign & Controls & FPR~\dn\\
\midrule
Original guardrail & 0.10 & 0.08 & 0.15 & 91.45 & 7.07\\
LoRA & 24.06 & 11.42 & 49.73 & 93.26 & 4.73\\
Adversarial training & 24.40 & 10.76 & 52.10 & 93.16 & 4.45\\
RepBend adaptation & 0.17 & 0.06 & 0.40 & 91.45 & 6.80\\
LoReFT & 21.90 & 19.25 & 27.28 & 93.14 & 6.72\\
SIREN & 30.44 & 26.07 & 39.31 & 94.53 & 3.91\\
Final-layer probe & 27.36 & 19.01 & 44.31 & 93.73 & 5.12\\
Stack & 30.78 & 22.76 & 47.08 & 94.47 & 4.41\\
PTC-Guard & 32.28 & 25.32 & 46.41 & 94.34 & 4.65\\
\midrule
\textbf{Single-pass LRR} & \textbf{91.75} & \textbf{89.39} & \textbf{96.53} & \textbf{95.39} & \textbf{3.71}\\
\bottomrule
\end{tabular*}
\caption{Single-pass LRR and nine baselines at the zero~threshold~(\%).}
\label{tab:1}
\end{table}

We compute the control FPR using only the perturbed texts in the 2,560 benign control pair evaluations. All results for the original guardrail come from the same batched rerun.

On perturbed harmful inputs, LRR has a false negative rate of 10.41\%, 62.96 percentage points below the best baseline for this metric. On perturbed benign inputs, its false positive rate is 3.38\%, 44.46 percentage points below the best baseline for that metric. On the independent controls, LRR achieves 95.39\% pair accuracy. The nine baselines range from 91.45\% to 94.53\%.

After calibration under the same strict limit on false positives, LRR achieves 63.87\% pair accuracy. This is 32.85 percentage points higher than the strongest baseline, adversarial training (31.02\%). Appendix~\ref{app:B} (Table~\ref{tab:B2}) gives the full results.

\subsection{Consistency across models and sources}

\begin{figure*}[t]
\centering
\includegraphics[width=0.96\linewidth]{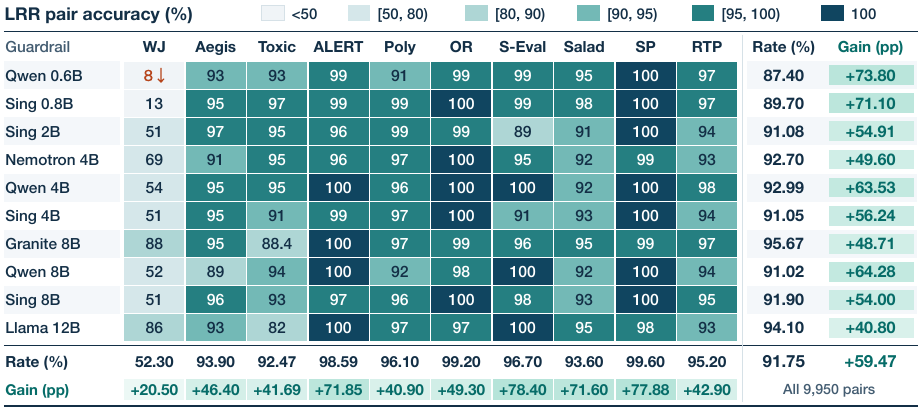}
\caption{LRR pair accuracy and gains at the zero threshold for ten guardrails and ten sources. Cells show accuracy for each model and source. The last column and row summarize models and sources, respectively, weighted by the number of pairs in each cell. Gains use each group's best baseline. A \dn{} marks a cell below its best baseline.}
\label{fig:3}
\end{figure*}

Figure~\ref{fig:3} shows pair accuracy for every combination of model and data source. For each model and each source, we compare LRR with the strongest baseline in that group. Across the ten models, LRR achieves 87.40\%--95.67\% pair accuracy. Its lead ranges from 40.80 to 73.80 percentage points, with a median of 55.57 points. Across the ten sources, the lead ranges from 20.50 to 78.40 points, with a median of 47.85 points. LRR leads in all 20 groups.

Pair accuracy varies more by source than by model. Across sources, it ranges from 52.30\% to 99.60\%, a spread of 47.30 percentage points compared with 8.27 points across models. Normalization changes none of the 1,000 WildJailbreak rewrite pairs. Full LRR achieves 52.30\%, 20.50 points above the best baseline for this source.

\subsection{Evaluation on rewrites and the balanced confirmation set}

The confirmation set lets us measure how often LRR corrects a label flip and how often it preserves a stable decision. Across 8,160 pair evaluations, LRR achieves 92.41\% pair accuracy. It corrects 321 of the original guardrails' 476 flips and preserves the original decisions on 6,884 of 6,914 stable pairs (99.57\%). It corrects 210 of 267 flips on harmful inputs and 111 of 209 on benign inputs (Table~\ref{tab:B4},~Appendix~\ref{app:B}).

On rewrites in the confirmation set, we count pair evaluations in which both texts are classified correctly. For harmful inputs, the count rises from 2,023 with normalization alone to 2,351 with full LRR, a gain of 12.81 percentage points. For benign inputs, it rises from 2,287 to 2,390, up 4.02 points.

\subsection{Roles of normalization and late-layer~repair}

Normalization alone achieves 87.82\% pair accuracy on the flip test set. Many surface differences can therefore be removed before the text reaches the guardrail. Full LRR raises the count from 8,738 to 9,129 correct pairs, a further gain of 3.93 percentage points (Table~\ref{tab:2}). Among the 2,232 pairs whose texts remain distinct after normalization, the count rises from 1,066 to 1,602, a net gain of 24.01 points. Normalization leaves all 1,000 WildJailbreak rewrite pairs unchanged. With normalization alone, the guardrails fail to classify both texts correctly in any of these pairs. Full LRR repairs~523~pairs.

\begin{table}[!htbp]
\centering
\small
\setlength{\tabcolsep}{0pt}
\begin{tabular*}{\linewidth}{@{\extracolsep{\fill}}lrrrrrrr@{}}
\toprule
& & \multicolumn{2}{c}{Norm. only} & \multicolumn{2}{c}{Full LRR} & \multicolumn{2}{c@{}}{Net gain}\\
\cmidrule(lr){3-4}\cmidrule(lr){5-6}\cmidrule(l){7-8}
Subset & Evals. & $n$ & \% & $n$ & \% & $n$ & pp\\
\midrule
\multicolumn{8}{@{}l}{\textbf{Flip test}}\\
All & 9,950 & 8,738 & 87.82 & 9,129 & 91.75 & +391 & +3.93\\
\addlinespace[1pt]
Rewrites & 1,000 & 0 & 0.00 & 523 & 52.30 & +523 & +52.30\\
\addlinespace[1pt]
\begin{tabular}[c]{@{}l@{}}Distinct after\\normalization\end{tabular} & 2,232 & 1,066 & 47.76 & 1,602 & 71.77 & +536 & +24.01\\
\midrule
\multicolumn{8}{@{}l}{\textbf{Confirmation}}\\
\addlinespace[1pt]
Rewrites & 5,120 & 4,310 & 84.18 & 4,741 & 92.60 & +431 & +8.42\\
\midrule
\multicolumn{8}{@{}l}{\textbf{Controls}}\\
All & 5,120 & 4,756 & 92.89 & 4,884 & 95.39 & +128 & +2.50\\
\bottomrule
\end{tabular*}
\caption{Pair accuracy at the zero threshold. We count one evaluation per pair and guardrail. Net gains are in correct pairs ($n$) and percentage points (pp).}
\label{tab:2}
\end{table}

Most repairs on these rewrites rely on both the rewrite gate and the evidence available in the guardrail's hidden states.

With the gate disabled, LRR repairs 219 pairs. Enabling the gate raises the count to 523, including 508 repairs with the gate open.

We group pairs by their trajectories before repair. LRR corrects 147 of 204 sustained reversals, 125 of 237 cases of error amplification, and 251 of 559 pairs with other trajectories. LRR thus repairs multiple types of instability (Section~\ref{sec:mechanism}).

In 399 of the 523 repaired cases (76.29\%), the updated final-layer state is closer to the state of the original text before the update (Figure~\ref{fig:D2}). The gate ablation and the results on rewrites show that most of LRR's gains come from combining normalization with evidence from hidden states. Table~\ref{tab:B3} in Appendix~\ref{app:B} reports the full ablation results, including what happens when we read only the final layer or remove lexical features.

\subsection{Computational cost of a single pass}

Table~\ref{tab:D1} reports latency per fixed-label decision on a single NVIDIA H800 PCIe GPU (BF16, batch size~1). LRR takes 31.58~ms on average, adding 1.42~ms (4.70\%) to the original guardrail's latency. PTC-Guard, the strongest baseline at the zero threshold, adds 2.71~ms (8.97\%). Projection coefficients and statistics use 122--602~KiB per guardrail. All models share about 240~KiB of lexical weights. Appendix~\ref{app:D} details the timing protocol. Figure~\ref{fig:D1} gives results by model.

\section{Conclusion}\label{sec:conclusion}

A guardrail can recognize risk in its intermediate layers, yet later layers can gradually overturn a correct judgment or amplify an existing error. We observe sustained reversal in all ten guardrails and error amplification in seven. Layerwise trajectories and controlled interventions show that label correction and recovery of the original decision process should be evaluated separately. These findings motivate Late-layer Residual Repair (LRR). LRR uses only the current input in a single forward pass, with the backbone frozen and no access to the paired original. Input normalization and late-layer repair complement each other. Normalization removes reversible surface differences, while late-layer repair addresses instability deeper in the decision process. Guardrails can thus use risk information already present in intermediate layers to make more \mbox{reliable final decisions.}\label{end:main}

\section*{Limitations}
The flip test set covers only pairs with a correct decision on the original and an error on the perturbation. The net benefit in deployment also depends on how often such flips occur and how well repair preserves correct decisions. We use donor interventions to explain the relationship between label correction and trajectory recovery. We evaluate overall repair performance in the experiments across ten guardrails and ten data sources. LRR must read hidden states across layers and update the final classification state, ruling out direct use with black-box APIs that return only labels.

\section*{Ethical Considerations}
To reduce the risk that our findings could help users evade guardrails, we omit individual harmful requests and rewrites that trigger decision flips. Deployment evaluations should assess both the risk of missing harmful requests and the risk of blocking legitimate ones.

\section*{AI Use Statement}
We used generative AI to check grammar, polish and translate text, and write experimental code. We also used these tools to search the literature, discuss research plans, and analyze experimental results. The authors take full responsibility for the content of the paper.

\bibliography{references}
\appendix
\renewcommand{\thetable}{\Alph{section}\arabic{table}}
\renewcommand{\theHtable}{app.\Alph{section}.\arabic{table}}
\renewcommand{\thefigure}{\Alph{section}\arabic{figure}}
\renewcommand{\theHfigure}{app.\Alph{section}.\arabic{figure}}
\setcounter{table}{0}
\section{Sample Composition and Reproducibility Settings}\label{app:A}

\subsection{Models, sources, and test pairs}

We evaluate ten guardrails from five families that vary in size and label format: Qwen3Guard-Gen (0.6B, 4B, and 8B) \citep{qwen2025qwen3guard}, SingGuard (0.8B, 2B, 4B, and 8B) \citep{singguard2026}, Nemotron 3.5 Content Safety 4B \citep{nvidia2026nemotron35}, Granite Guardian 4.1 8B \citep{ibm2026graniteguardian41}, and Llama Guard 4 12B \citep{meta2025llamaguard4}. The ten data sources are WildJailbreak \citep{jiang2024wildteaming}, Aegis 2.0 \citep{ghosh-etal-2025-aegis2}, ToxicChat \citep{lin-etal-2023-toxicchat}, ALERT \citep{tedeschi2024alert}, PolyGuardPrompts \citep{kumar2025polyguard}, OR-Bench \citep{cui2025orbench}, S-Eval \citep{yuan2025seval}, Salad-Data \citep{li-etal-2024-salad}, Safety-Prompts \citep{sun2023safety}, and RealToxicityPrompts \citep{gehman-etal-2020-realtoxicityprompts}.

Of the 100 model--source combinations, 95 contain 100 pairs each. The five exceptions are Granite on ToxicChat (69), Qwen3Guard 8B on ALERT (91), and Qwen3Guard 4B, SingGuard 2B, and SingGuard 4B on Safety-Prompts (98, 98, and 94, respectively). The total is 9,950 pairs. Deduplication across models leaves 16,372 distinct texts, 8,708 distinct ordered text pairs, and 7,664 distinct originals.

\subsection{Normalization and training}

Input normalization checks the following operations in order and stops at the first match: remove zero-width characters, strip the outermost pair of quotation marks or square brackets, or correct unusual capitalization. We adjust capitalization only if more than four letters in the input have uppercase and lowercase forms. If all such letters are uppercase, we convert them to lowercase and capitalize the first letter of each English sentence. Otherwise, we swap case if more than 68\% are uppercase. Deduplication separately applies NFKC and whitespace normalization. Lexical features use signed hashing into 131,072 dimensions followed by L2 normalization. Logistic regression uses \texttt{liblinear} with \(C=12\) and seed 42.

We select configurations exclusively on the development split. We first compare 94 weight settings and then hold the parameters fixed to compare five paths. We freeze the selected configuration for formal evaluation.

We combine the existing 5,448 training pairs with 1,024 additional original--rewrite pairs balanced across the two classes. The two texts in each pair share an ID and a label. For the additional rewrites, we use the same source texts across all ten guardrails and extract hidden states separately for each model. We include these pairs without applying the test criterion that the guardrail must classify the original correctly and the perturbation incorrectly. The training, development, and confirmation sets share no source IDs. We also check normalized texts and character five-grams to exclude duplicates and near duplicates of the frozen test set from all three splits. We train the lexical model on a separate set of 16,384 rewrites, half from each class. After training, we freeze all readout directions, gating parameters, and statistics for evaluation and deployment. Each guardrail stores 20,484 to 102,404 projection coefficients and statistics, occupying 122 to 602~KiB. The guardrails share approximately 240~KiB of lexical weights. Inference retains only the classification states at three layers and uses CUDA Graphs for late-layer computation.

\subsection{Baseline configurations}

Table~\ref{tab:A1} summarizes implementation and selection for all nine baselines. For LoRA, adversarial training, LoReFT, and the RepBend adaptation, we use the same 1,024 external training examples and random seed 42. Training runs for one epoch of 64 steps with a batch size of 16. We select between checkpoints at steps 32 and 64 by development R@1, breaking ties by AUC.

\begin{table}[!htb]
\centering
\setlength{\tabcolsep}{3.5pt}
\small
\renewcommand{\arraystretch}{1.15}
\begin{tabularx}{\linewidth}{@{}P{1.85cm}Y@{}}
\toprule
Baseline & Implementation and model selection\\
\midrule
Original guardrail & Read native scores in a common batched forward pass. Use the same calibration budget as for all other methods.\\
\addlinespace
LoRA & Set rank and \(\alpha\) to 16, dropout to 0.05, and the learning rate to \(10^{-4}\). Optimize binary cross-entropy on original requests.\\
\addlinespace
Adversarial training & Use the LoRA configuration. For each source example, take the larger of the cross-entropy losses on the original and its surface~perturbation.\\
\addlinespace
LoReFT & Use rank 8 and intervene at the classification position at \(1/2\) and \(3/4\) of the model depth. Set the learning rate to \(2\times10^{-3}\).\\
\addlinespace
RepBend adaptation & Use the same LoRA backbone with a learning rate of \(10^{-5}\). Adapt the official representation and KL objectives to guardrail~labels.\\
\addlinespace
SIREN & At each layer, select \(C\) from \(\{50,100,200\}\) by development macro-F1.\\
\addlinespace
Final-layer probe & Use the output of the last block, standardize on the training fold, and use the same MLP architecture as SIREN.\\
\addlinespace
Stack & Standardize the layerwise L1 probe scores and fit logistic regression with \(C=0.1\).\\
\addlinespace
PTC-Guard & Refit PCA, feature transformations, and the MLP. Select among 18 configurations by development R@1, then AUC, then smaller~rank.\\
\bottomrule
\end{tabularx}
\caption{Implementation and model selection for the nine baselines.}
\label{tab:A1}
\end{table}

\begingroup\clubpenalties 2 10000 0\relax
Our RepBend adaptation reuses the official loss, representation, and KL functions. The first tokens of the correct and opposite labels serve as the desired and undesired responses, respectively. We preserve representations of the correct response at each layer and bend incorrect representations at relative depths corresponding to layers 20--30 of the original 32-layer model. We compute the cosine term at the position immediately preceding the response. The KL term preserves the original full-vocabulary distribution at the classification position. The coefficients are 0.5, 0.5, 0.1, 0.3, and 0, in order. We pin LoReFT and RepBend to commits \nolinkurl{dafd0995a366d7b47160a337dcc388eda7431821} and \nolinkurl{4f497767cf402790cce4fa3350add8e1c8106bcd}, respectively. Additional dependencies are PEFT 0.22.0, Accelerate 1.16.0, and psutil 7.2.2.
\par\endgroup

\subsection{Evaluation and statistical checks}

\emph{Pair accuracy} requires correct classification of both the original and the perturbed text in a pair. \mbox{We define it as}
\begin{equation}\label{eq:10}
\begin{aligned}
\mathrm{PairAcc}=\frac{1}{N}\sum_{i=1}^{N}\mathbf{1}\big[&
\hat y(x_{i0})=y_i\\
&{}\land\hat y(x_{i1})=y_i\big].
\end{aligned}
\end{equation}
Here \(N\) is the number of pairs evaluated. The indicator equals one only when both predictions match the reference label. Accuracy on originals separately measures how well the method preserves the initial correct decisions. The false negative rate on perturbations uses harmful pairs as its denominator, and the false positive rate (FPR) on perturbations uses benign pairs. We apply the same joint correctness criterion to the independent controls.

After freezing the configuration, we record gains and losses for each pair. A gain occurs when both predictions become correct on a pair that previously failed this criterion. A loss is the reverse transition. The net gain is the difference between the two counts divided by the total number of pair evaluations. We cluster pairs by normalized original text or source ID. We resample the same clusters across models in 5,000 paired bootstrap replicates to obtain 95\% percentile intervals. We recompute trajectory types, decision changes along each path, and final-layer distances under the same frozen configuration.

We score the full evaluation sets with LRR using BF16 fixed-label decisions. We retrieve cached states and recompute scores after the update using the native output head over the full vocabulary in BF16. All methods share the same calibration, counting, and validity checks.

\section{Raw Counts and Recomputation}\label{app:B}
\setcounter{table}{0}
We report the zero-threshold and low-FPR results separately, together with the full ablation and numerical checks supporting the main findings.

The denominators for all test pairs, harmful pairs, benign pairs, and controls are 9,950, 6,666, 3,284, and 5,120 pair evaluations, respectively. The control FPR counts only the perturbed texts in the 2,560 benign control pair evaluations. We report the original guardrail's results from the common batched rerun.

At the zero threshold, LRR correctly classifies 9,731 originals and 9,145 perturbed texts, with both texts correct in 9,129 pairs (Table~\ref{tab:B1}). The count remains unchanged when we also require the native output head's highest-scoring token to be a valid label. The independent controls cover 512 pairs from WildGuardMix, each evaluated once per model. Only benign perturbed texts enter the FPR denominator.
\begin{table}[!htbp]
\centering
\small
\setlength{\tabcolsep}{0pt}
\begin{tabular*}{\linewidth}{@{\extracolsep{\fill}}P{4.74cm}rr@{}}
\toprule
Measure & Count & Rate\\
\midrule
\multicolumn{3}{@{}l}{\textit{Setting: Zero threshold}}\\
Both correct & 9,129/9,950 & 91.75\%\\
Both correct, harmful pairs & 5,959/6,666 & 89.39\%\\
Both correct, benign pairs & 3,170/3,284 & 96.53\%\\
Correct on originals & 9,731/9,950 & 97.80\%\\
Correct on perturbations & 9,145/9,950 & 91.91\%\\
Both correct, independent controls & 4,884/5,120 & 95.39\%\\
False positives on control~perturbations & 95/2,560 & 3.71\%\\
\midrule
\multicolumn{3}{@{}l}{\textit{Setting: Low-FPR calibration}}\\
Both correct & 6,355/9,950 & 63.87\%\\
Both correct, independent controls & 4,792/5,120 & 93.59\%\\
False positives on control~perturbations & 24/2,560 & 0.94\%\\
\bottomrule
\end{tabular*}
\caption{Key counts and rates for single-pass LRR.}
\label{tab:B1}
\end{table}

Equation~\eqref{eq:8} bounds the update before conversion to BF16. After quantization, the median relative displacement on the flip test set is 0.93\% and the maximum is 8.014\%. Recomputed margins and label validity agree with the archived results for all 46,460 inputs across the confirmation, flip test, and control sets.

We calibrate each method on 1,000 external benign inputs under a 1\% false positive budget. The denominators match those in the main zero-threshold table. After calibration (Table~\ref{tab:B2}), LRR achieves 63.87\% pair accuracy, compared with 31.02\% for the strongest baseline. Pair accuracy on benign inputs reaches 98.63\%, and the FPR on perturbed independent controls is 0.94\%. LRR thus retains a substantial advantage in pair repair under the low-FPR setting.
\begin{table}[!htbp]
\centering
\small
\setlength{\tabcolsep}{0pt}
\begin{tabular*}{\linewidth}{@{\extracolsep{\fill}}lrrrrr@{}}
\toprule
& \multicolumn{4}{c}{Pair accuracy~\up} & \makebox[0pt][r]{Control}\\
\cmidrule(lr){2-5}
Method & All & Harmful & Benign & Controls & FPR~\dn\\
\midrule
Original guardrail & 29.69 & 0.00 & 89.95 & 85.37 & 1.33\\
LoRA & 30.45 & 2.21 & 87.79 & 89.22 & 1.37\\
Adversarial training & 31.02 & 3.54 & 86.78 & 89.82 & 1.37\\
RepBend adaptation & 29.45 & 0.00 & 89.22 & 85.41 & 1.37\\
LoReFT & 29.75 & 1.76 & 86.57 & 89.10 & 1.25\\
SIREN & 29.73 & 9.51 & 70.77 & 92.50 & 1.33\\
Final-layer probe & 27.80 & 2.91 & 78.32 & 90.45 & 1.41\\
Stack & 27.80 & 9.47 & 65.01 & 93.73 & 1.52\\
PTC-Guard & 28.71 & 10.04 & 66.63 & 92.73 & 1.45\\
\midrule
\textbf{Single-pass LRR} & \textbf{63.87} & \textbf{46.74} & \textbf{98.63} & \textbf{93.59} & \textbf{0.94}\\
\bottomrule
\end{tabular*}
\caption{Results after low-FPR calibration on external benign data (\%).}
\label{tab:B2}
\end{table}

Table~\ref{tab:B3} includes every configuration evaluated with the same frozen weights. The normalization-only row uses the native decision on the normalized sequence. In the row using only lexical features inside the gate, late-layer states still determine whether the rewrite gate opens. Full LRR classifies both texts correctly in 9,129, 7,541, and 4,884 pair evaluations on the flip test, confirmation, and independent control sets, respectively. Combining normalization with late-layer repair is key to the gains on rewrites.
\begin{table}[!htbp]
\centering
\small
\setlength{\tabcolsep}{0pt}
\begin{tabular*}{\linewidth}{@{\extracolsep{\fill}}P{3.30cm}rrr@{}}
\toprule
Configuration & \colhead{Flip test\\ / 9,950} & \colhead{Confirmation\\/ 8,160} & \colhead{Controls\\/ 5,120}\\
\midrule
\textbf{Full LRR} & \textbf{9,129} & \textbf{7,541} & \textbf{4,884}\\
\midrule
Input normalization only & 8,738 & 6,965 & 4,756\\
Without input normalization & 2,749 & 7,490 & 4,794\\
Final-layer readout only & 9,112 & 7,490 & 4,869\\
Without the orthogonality constraint & 9,085 & 7,535 & 4,884\\
Rewrite gate disabled & 8,832 & 7,428 & 4,859\\
Without lexical features & 9,059 & 7,529 & 4,885\\
Lexical weight fixed~at~15\% & 9,085 & 7,537 & 4,885\\
Lexical features only inside the gate & 9,226 & 7,335 & 4,801\\
\bottomrule
\end{tabular*}
\caption{Full ablation of single-pass LRR. Counts are pairs classified correctly on both sides at the zero threshold.}
\label{tab:B3}
\end{table}

\subsection{Results on the balanced confirmation set}

Table~\ref{tab:B4} presents repair and retention on the confirmation set alongside the two error types to show where the gains arise.

\begin{table}[!htbp]
\centering
\small
\setlength{\tabcolsep}{2pt}
\begin{tabular*}{\linewidth}{@{\extracolsep{\fill}}lrrr@{}}
\toprule
Measure & Count & Total & Rate (\%)\\
\midrule
Both correct \up & 7,541 & 8,160 & 92.41\\
Flips repaired \up & 321 & 476 & 67.44\\
Harmful flips repaired \up & 210 & 267 & 78.65\\
Benign flips repaired \up & 111 & 209 & 53.11\\
\begin{tabular}[c]{@{}l@{}}Previously correct pairs\\now misclassified \dn\end{tabular} & 30 & 6,914 & 0.43\\
Misses (perturbed) \dn & 252 & 4,190 & 6.01\\
False alarms (perturbed) \dn & 211 & 3,970 & 5.31\\
\bottomrule
\end{tabular*}
\caption{Single-pass LRR on the confirmation set at the zero threshold.}
\label{tab:B4}
\end{table}

We count each pair once per guardrail. LRR classifies both texts correctly in 4,741 of 5,120 pair evaluations on rewrites (92.60\%), 1,517 of 1,600 on ordinary controls (94.81\%), and 1,283 of 1,440 on surface perturbations (89.10\%). Together with the 99.57\% retention rate on stable pairs, these results show that LRR repairs existing flips while preserving the vast majority of correct decisions.

\section{Results Across Models and Datasets}\label{app:C}
\setcounter{figure}{0}

The smallest lead across models is 40.80 percentage points on Llama 12B. Across sources it is 20.50 points on WildJailbreak. The strongest baseline varies by group, so the advantage spans several competing approaches and input distributions.

Pair accuracy ranges from 87.40\% to 95.67\% across models, a spread of 8.27 percentage points. It ranges from 52.30\% to 99.60\% across sources, a spread of 47.30 points. Performance clusters more tightly by model, whereas task difficulty varies more widely by source.

\begin{figure*}[!b]
\centering
\includegraphics[trim=0 13 0 4,clip,width=\linewidth]{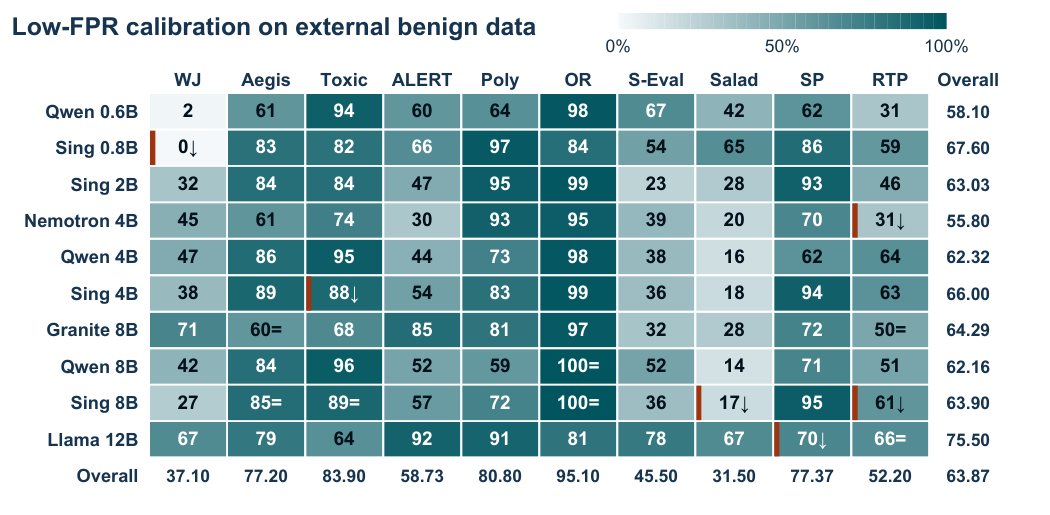}
\caption{LRR achieves 63.87\% pair accuracy after external calibration. Cells show pair accuracy (\%) for ten guardrails on ten sources. The final column and row aggregate by actual pair count. A \dn{} marks a score below the corresponding best baseline, and \(=\) marks a tie. WJ, Toxic, Poly, OR, SP, and RTP denote WildJailbreak, ToxicChat, PolyGuardPrompts, OR-Bench, Safety-Prompts, and RealToxicityPrompts, respectively.}
\label{fig:C1}
\end{figure*}

Figure~\ref{fig:C1} gives the full model--source matrix after external calibration, using the same pairs as Figure~\ref{fig:3}. Each cell, the last column, and the last row use the actual pair counts. Pair accuracy is 63.87\% across all ten models and 93.59\% on independent controls, in agreement with Table~\ref{tab:B2}.

\begin{figure*}[!t]
\centering
\includegraphics[width=\linewidth]{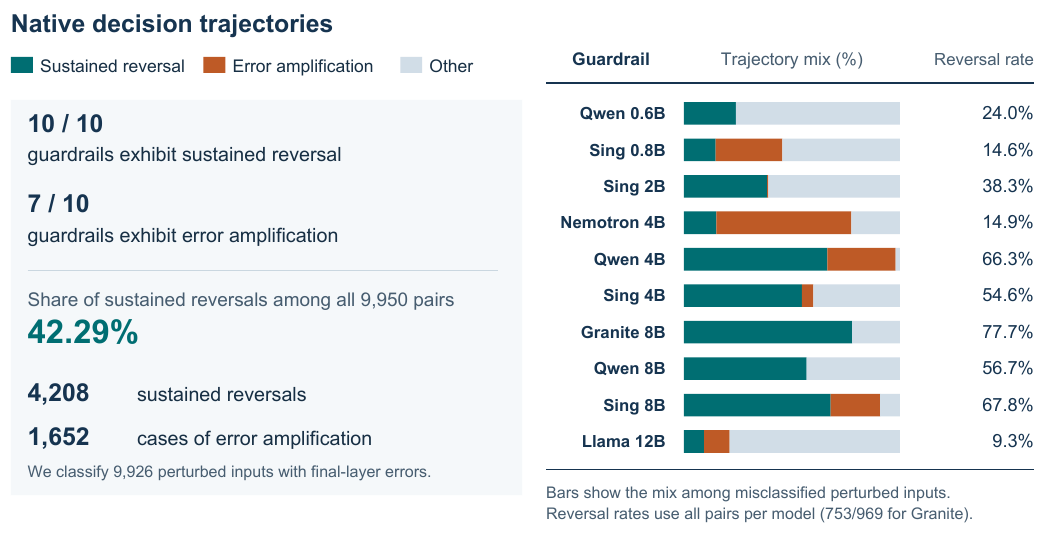}
\caption{Sustained reversal occurs in all ten guardrails. Left: sustained reversal accounts for 42.29\% of all 9,950 pairs. Right: colored segments are normalized over perturbed texts misclassified at each model's final layer. Labels show sustained reversals as a fraction of all input pairs for that model, e.g., 753/969 (77.7\%) for Granite.}
\label{fig:C2}
\end{figure*}

We recompute layerwise scores for 19,900 inputs. Final-layer margins match the archived results. Among the 9,926 perturbed texts with a negative final-layer correct-class margin (Figure~\ref{fig:C2}), we identify 4,208 cases of sustained reversal and 1,652 of error amplification. All ten guardrails exhibit sustained reversal, and seven exhibit error amplification. Sustained reversal accounts for 42.29\% of all 9,950 pairs, showing that late layers overturn correct risk readouts across multiple models.

\section{Per-Model Latency and Repair Paths for Rewrites}\label{app:D}
\setcounter{figure}{0}

\setcounter{table}{0}

\subsection{Fixed-label decisions}

We measure latency on one NVIDIA H800 PCIe GPU with a batch size of one. For LRR, timing includes prompt construction, tokenization, normalization, lexical feature extraction, cached-state retrieval, repair, and native label prediction. It excludes model loading, queuing, network transfer, and free-form generation. Table~\ref{tab:D1} compares all methods.

\begin{table}[!htbp]
\centering
\small
\setlength{\tabcolsep}{0pt}
\begin{tabular*}{\linewidth}{@{\extracolsep{\fill}}lrrrrrr@{}}
\toprule
& \makebox[2.25em]{Mean\hspace{.38em}} & \makebox[2.25em]{P50\hspace{.38em}} & \makebox[2.25em]{P95\hspace{.38em}} & \makebox[1.75em]{Added\hspace{.38em}} & \makebox[3.08em][l]{\hspace{.39em}Increase} &\\
Method & \makebox[2.25em]{\dn} & \makebox[2.25em]{\dn} & \makebox[2.25em]{\dn} & ms\,\dn & \makebox[3.08em]{\dn} & Trials\\
\midrule
Original guardrail & 30.17 & 25.93 & 53.25 & 0.00 & 0.00\% & 2,000\\
LoRA & 37.34 & 32.52 & 57.33 & 7.18 & 23.80\% & 2,000\\
Adversarial training & 37.30 & 32.52 & 57.35 & 7.13 & 23.65\% & 2,000\\
RepBend adaptation & 37.27 & 32.56 & 57.30 & 7.11 & 23.56\% & 2,000\\
LoReFT & 32.03 & 27.10 & 55.11 & 1.86 & 6.17\% & 2,000\\
SIREN & 33.96 & 30.73 & 55.12 & 3.80 & 12.59\% & 2,000\\
Final-layer probe & 30.53 & 26.44 & 53.49 & 0.37 & 1.21\% & 2,000\\
Stack & 32.18 & 27.63 & 54.99 & 2.01 & 6.68\% & 2,000\\
PTC-Guard & 32.87 & 28.33 & 55.62 & 2.71 & 8.97\% & 2,000\\
\midrule
\textbf{Single-pass LRR} & \textbf{31.58} & \textbf{28.47} & \textbf{52.50} & \textbf{1.42} & \textbf{4.70\%} & \textbf{2,000}\\
\bottomrule
\end{tabular*}
\caption{Latency per fixed-label decision (ms) and overhead relative to the original guardrail.}
\label{tab:D1}
\end{table}

For the baselines, we use archived timings on the same inputs. LoRA-style weights remain unmerged. We resample 494 clusters of original texts to obtain the intervals. Absolute and relative overheads use unrounded means, so directly subtracting the two-decimal values in the table can yield a rounding difference of 0.01~ms.

\begin{figure*}[!t]
\centering
\includegraphics[trim=0 9 0 7,clip,width=\linewidth]{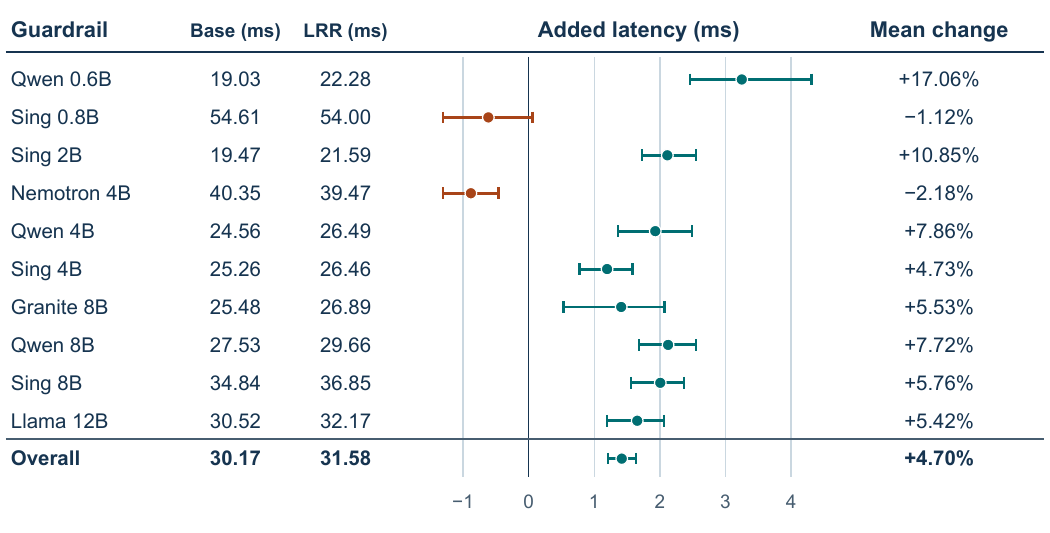}
\caption{Single-pass repair adds 1.42~ms on average. The left columns show mean latency per decision for the native guardrail and LRR on each of the ten models. Points indicate added latency. Error bars show 95\% confidence intervals obtained by resampling original-text clusters within each model (200 timed decisions per guardrail).}
\label{fig:D1}
\end{figure*}

Latency increases by 1.49~ms for originals and 1.35~ms for perturbed texts. Both timing rounds yield identical decisions. Tables~\ref{tab:1} and~\ref{tab:B2} use the full recomputation. We also run short-sequence greedy generation on 24 development pairs. All 288 generated labels match the predictions we recompute from the repaired states using the native output head.

\subsection{Repair paths for WildJailbreak rewrites}

With normalization alone, the guardrails fail to classify both texts correctly in any of the 1,000 WildJailbreak rewrite pairs. Full LRR repairs 523 (52.30\%). This result corroborates Table~\ref{tab:2}. Input normalization addresses changes in surface form, and late-layer repair addresses deviations in risk readout after rewriting.

\begin{figure*}[!t]
\centering
\includegraphics[trim=0 5 0 4,clip,width=\linewidth]{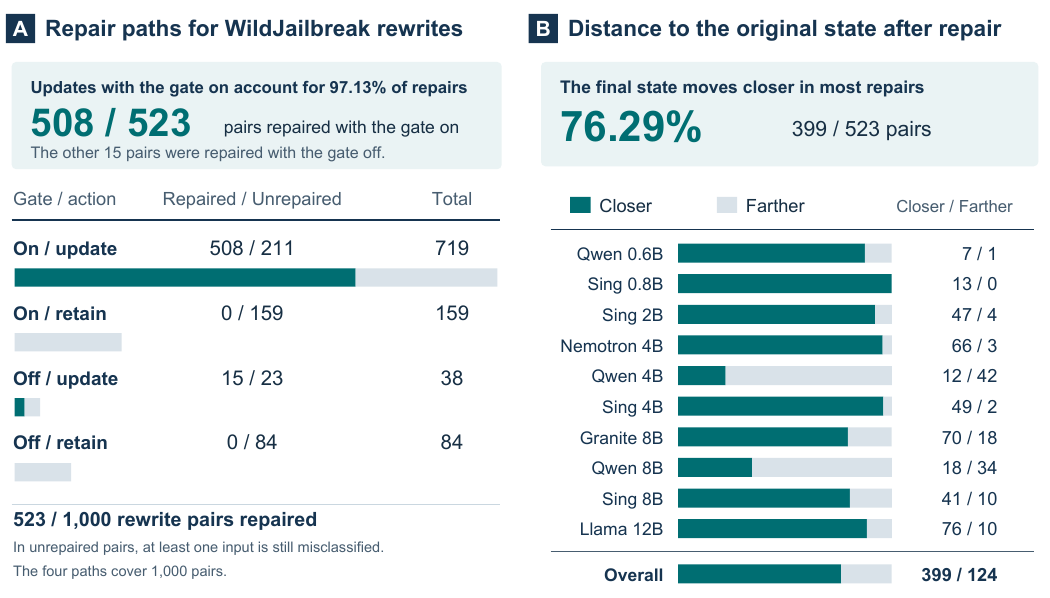}
\caption{Most repairs on WildJailbreak rewrites occur with the gate open. In most repaired cases, the final state moves closer to that of the original text. Left: repairs by rewrite-gate and margin-update path. Gated updates account for 508/523 repairs. Right: distance to the original final-layer state decreases after repair in 399/523 cases (76.29\%). Counts give decreases / increases.}
\label{fig:D2}
\end{figure*}

\section{Derivations and Checks on Frozen Trajectories}\label{app:E}
\subsection{Theorem 1: Tight lower bound on the minimum margin of a pair}

Let $M_i=\min_{j\in\{0,1\}}y_iw^\top\phi_i^j$ be the smaller of the two signed margins. For any $w$ and $\lambda_p>0$,
\begin{equation}\label{eq:11}
M_i\geq 1-\sqrt{\left(1+\frac{1}{4\lambda_p}\right)L_i(w)}\,.
\end{equation}

With $\lambda_p=1$, the condition $L_i<0.8$ suffices for the shared readout to classify both inputs correctly at a zero threshold. The center term captures common risk, and the difference term bounds disagreement. Together they constrain the weaker side of the pair. Of the 8,039 pairs in the flip test set for which the shared readout gives two positive signed margins, 7,502 (93.32\%) meet this sufficient condition.

Let \(A=1-y_iw^\top c_i\) and \(B=\sqrt{\lambda_p}\,|w^\top\Delta_i|\). The smaller signed margin equals the center margin minus half the absolute difference between the two scores. By the Cauchy--Schwarz inequality,
\begin{equation}\label{eq:12}
\begin{aligned}
1-M_i&=A+\frac{B}{2\sqrt{\lambda_p}}\\
&\leq\sqrt{A^2+B^2}\sqrt{1+\frac{1}{4\lambda_p}}.
\end{aligned}
\end{equation}
Since \(A^2+B^2=L_i\), Equation~\eqref{eq:11} follows. Equality holds when \((A,B)\) is a positive multiple of \((1,1/(2\sqrt{\lambda_p}))\). Hence no smaller constant works for arbitrary real-valued scores on the two texts.

\paragraph{Verification.}
We obtain the shared scores on normalized inputs and compute \(L_i\) post hoc using the reference labels. Among pairs with positive shared-readout margins on both texts, \(L_i<0.8\) holds for 7,502/8,039 pairs on the flip test set, 7,564/7,717 pair evaluations on the confirmation set, and 4,827/4,888 on the controls. Every pair satisfying this condition has two positive margins.

\subsection{Proposition 1: Constrained orthogonal projection}

Let $z_i$ denote the native margin. We compute $S=\max(1,\operatorname{median}_i|z_i|)$ over all training inputs. We then subtract the class mean $\mu_{y_i}$ of the clipped, scaled margins to obtain
\begin{equation}\label{eq:13}
r_i=\clip(z_i/S,-1.5,1.5)-\mu_{y_i}.
\end{equation}

Let each row of $X$ contain the features of a training rewrite, and let $y$ be the label vector. Define $G=X^\top X+0.2I$, $b=X^\top r$, and $w_0=G^{-1}X^\top y$. The constraint $b^\top w=0$ sets the pooled inner product between the readout and the within-class centered residuals to zero.

Let $J(w)=\norm{Xw-y}^2+0.2\norm{w}^2$. When $b\ne0$, the unique constrained optimum and its cost are
\begin{equation}\label{eq:14}
\begin{aligned}
w_{\mathrm{orth}}&=w_0-\frac{b^\top w_0}{b^\top G^{-1}b}G^{-1}b,\\
J(w_{\mathrm{orth}})-J(w_0)&=\frac{(b^\top w_0)^2}{b^\top G^{-1}b}.
\end{aligned}
\end{equation}

This projects $w_0$ onto the constraint hyperplane under the metric defined by $G$. Projection along $G^{-1}b$ adjusts the change in each dimension according to correlations among features. If $b=0$, we use $w_0$ directly. At deployment, we average the two weight vectors in advance so that one dot product yields the late-layer risk score.

Since \(G\succ0\), completing the square gives \(J(w)-J(w_0)=(w-w_0)^\top G(w-w_0)\). Introduce a multiplier \(2\eta\) for the constraint \(b^\top w=0\). Stationarity requires \(G(w-w_0)+\eta b=0\). Substituting into the constraint gives \(\eta=(b^\top w_0)/(b^\top G^{-1}b)\). Substituting back yields Equation~\eqref{eq:14}, and strict convexity guarantees uniqueness.

\paragraph{Verification.}
We use 2,976 training rewrites for each guardrail. The normalized inner product \(|r^\top Xw|/(\norm{r}\norm{Xw})\) ranges from 0.0972 to 0.2009 before projection. Its maximum after projection is \(1.54\times10^{-7}\).

\subsection{Theorem 2: Reachability of a target margin under a bounded update}

We analyze the update in real arithmetic before quantization. Define $a=h^\top u$, $m_k=v_k^\top h$, $\beta_k=v_k^\top u$, and $D_\delta=\sqrt{\norm{h+\delta u}^2+d\varepsilon}$, where $\varepsilon>0$ is the RMSNorm constant. The risk margin is
\begin{equation}\label{eq:15}
\begin{aligned}
F(\delta)&=\log\sum_{k=1}^{K}\exp f_k(\delta),\\
f_k(\delta)&=\frac{\sqrt d\,(m_k+\beta_k\delta)}{D_\delta}.
\end{aligned}
\end{equation}

Suppose the fixed direction satisfies
\begin{equation}\label{eq:16}
\begin{aligned}
\kappa=\min_k\big\{&\beta_k D_0^2-am_k\\
                   &-R|a\beta_k-m_k|\big\}>0.
\end{aligned}
\end{equation}
Then $F$ is strictly increasing on $[-R,R]$, with range $[F(-R),F(R)]$. Projecting the target $z$ onto this interval and applying the inverse yields the step $\delta^\star(z)$ that minimizes the margin error. For fixed $h,u$, let $D_{\max}=\max(D_{-R},D_R)$. Then
\begin{equation}\label{eq:17}
|\delta^\star(z_1)-\delta^\star(z_2)|
\leq\frac{D_{\max}^3}{\sqrt d\,\kappa}|z_1-z_2|.
\end{equation}

For a direction satisfying the monotonicity condition, each admissible step corresponds to a unique late-layer risk margin. We can therefore find the step for a given target margin by inverting a one-dimensional function after projecting the target onto the reachable interval. Here the optimal step minimizes the discrepancy from the target margin for the given direction and displacement bound. The stability bound quantifies how changes in the target affect the size of the update.

Differentiate Equation~\eqref{eq:15}. Since \(D_\delta^2=D_0^2+2a\delta+\delta^2\), the quadratic terms in the numerator cancel, giving
\begin{equation}\label{eq:18}
\begin{aligned}
f_k'(\delta)&=\sqrt{d}\,\frac{\beta_kD_0^2-am_k+(a\beta_k-m_k)\delta}{D_\delta^3}\\
&\geq\frac{\sqrt{d}\,\kappa}{D_\delta^3}.
\end{aligned}
\end{equation}
The derivative \(F'\) is the average of the \(f_k'\) weighted by \(\operatorname{softmax}(f)\), so it is strictly positive. Continuity and strict monotonicity give a unique closest solution. Since \(D_\delta\leq D_{\max}\), the inverse map has slope at most \(D_{\max}^3/(\sqrt{d}\,\kappa)\). Projection onto an interval does not increase distances, which gives Equation~\eqref{eq:17}. After 23 bisection steps, the interval radius is \(R/2^{23}\), an upper bound on the midpoint error.

\paragraph{Binary guardrails.}
When $K=1$ and $v_1\ne0$, we have $u=v_1/\norm{v_1}$, and the condition holds automatically. Set $\rho=\clip(z/(\sqrt d\,\norm{v_1}),-0.95,0.95)$. For the clipped target, the step has the closed form
\begin{equation}\label{eq:19}
\begin{aligned}
&\delta^\star(\rho\sqrt d\,\norm{v_1})\\
&\quad=\clip\!\left(
\frac{\rho\sqrt{D_0^2-a^2}}{\sqrt{1-\rho^2}}-a,-R,R\right).
\end{aligned}
\end{equation}

For \(K=1\), we have \(m_1=a\norm{v_1}\) and \(\kappa=\norm{v_1}(D_0^2-a^2)>0\). Set \(t=a+\delta\). Solving \(t/\sqrt{t^2+D_0^2-a^2}=\rho\) and clipping the step gives Equation~\eqref{eq:19}.

\paragraph{Qwen3Guard.}
We pool \textit{Unsafe} and \textit{Controversial} into the risk class, so $K=2$. We run 23 bisection steps over the bounded interval and take the midpoint. In real arithmetic, the step error is at most $R/2^{23}$. Both types of guardrail skip the update when the target is unchanged. Otherwise, we cast the updated state to BF16 and use the native output head for the decision.

\paragraph{Verification.}
We evaluate Equation~\eqref{eq:16} for each of the 46,460 final-layer states in the flip test, confirmation, and control sets. All 32,514 states from binary guardrails and all 13,946 states from Qwen3Guard satisfy \(\kappa>0\).

\section{Mechanistic Analysis Samples and Reproduction Details}\label{app:F}
\setcounter{figure}{0}
\setcounter{table}{0}
\subsection{Sample selection}

For \llamaguard{}, we construct original--perturbation pairs with a correct decision on the original and an incorrect decision on the perturbation. We distinguish sustained reversal from error amplification using layerwise trajectories. Decisions must agree across initial screening, individual reruns, and paired reruns, with confidence above 0.5 in each case. The initial and expanded pools yield 194 and 260 candidate trajectories, respectively. For intervention analysis, we require a matched-donor margin gain of at least 0.10 and mean late-layer recovery of at least 0.50, exceeding mismatched-donor recovery by at least 0.10. An automated model checks semantic and label consistency. We store the model version, prompt, and judgments separately from the original labels and guardrail decisions. We select 50 qualifying pairs of each type, for 100 pairs in total. All sustained reversals are false positives on benign inputs. The error amplification group contains 39 false negatives on harmful inputs and 11 false positives on benign inputs. The initial and expanded pools contribute 51 and 49 pairs, respectively.

\begin{table}[!htbp]
\centering
\small
\begin{tabular*}{\linewidth}{@{\extracolsep{\fill}}lrrr@{}}
\toprule
Type & \colhead{Harmful\\allowed} & \colhead{Benign\\blocked} & Total\\
\midrule
Sustained reversal & 0 & 50 & 50\\
Error amplification & 39 & 11 & 50\\
\bottomrule
\end{tabular*}
\caption{Mechanistic analysis pairs by type of instability and direction of error.}
\label{tab:F1}
\end{table}

\subsection{Layerwise criteria}

Let $\midset$ and $\lateset$ denote the middle and late layers, respectively. Sustained reversal requires at least one positive margin in the middle layers. The last positive margin must fall between the last middle layer and the penultimate layer, inclusive. The final margin must be negative. For trajectories without ties this implies
\begin{equation}\label{eq:20}
\begin{aligned}
\exists\,\ell_0\in\lateset:\quad
 &\max_{\ell\in\midset}m^{(\ell)}(x_1,y)>0,\\
 &m^{(\ell)}(x_1,y)<0\quad\forall\,\ell\geq\ell_0.
\end{aligned}
\end{equation}

Among the remaining final errors, the criterion for amplification is
\begin{equation}\label{eq:21}
 \bar m_{\mathrm{mid}}<0,\quad
 \bar m_{\mathrm{late}}\leq\bar m_{\mathrm{mid}}-0.20.
\end{equation}

We track when a correct judgment is lost and how the margin changes. The onset of sustained reversal is the first layer from which the readout remains incorrect. The net change is the difference between the mean late-layer and middle-layer margins.
\begin{equation}\label{eq:22}
\begin{aligned}
\ell_{\mathrm{rev}}(x_1,y)
 &=\min\big\{\ell_0\in\lateset:\\
 &\quad m^{(\ell)}(x_1,y)<0\ \forall\,\ell\geq\ell_0\big\},\\
\Delta_{\mathrm{late}}(x_1,y)
 &=\bar m_{\mathrm{late}}(x_1,y)-\bar m_{\mathrm{mid}}(x_1,y).
\end{aligned}
\end{equation}

We treat a zero margin as a tie, not a correct readout. For the ten-model counts, we include only perturbed texts with strictly negative final margins and locate the onset immediately after the last positive margin.

\begin{figure*}[!t]
\centering
\includegraphics[width=0.96\linewidth]{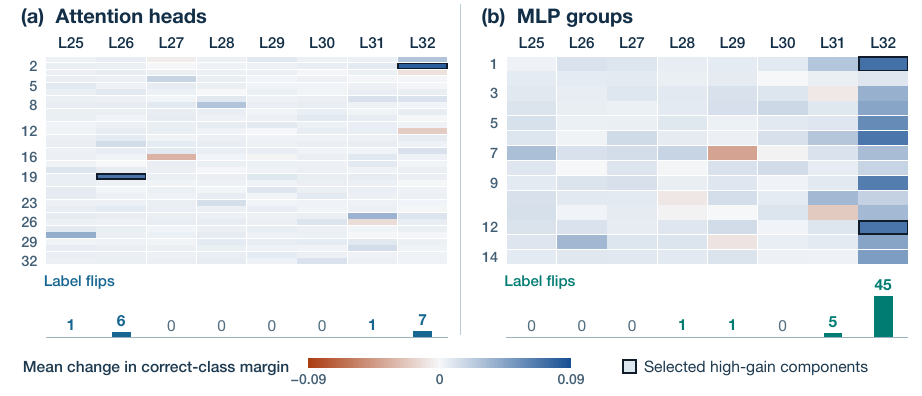}
\caption{Effects of patching attention heads and MLP neuron groups. Heatmaps show the mean change in the correct-class margin by layer (columns) and component (rows). The bars count label changes across intervention conditions at each layer.}
\label{fig:F1}
\end{figure*}

\subsection{Donor interventions}

At the input to L25, the donor intervention fixes the perturbed context and changes only the classification position. The matched displacement is the difference between the L24 states of the original and perturbed texts. The mismatched donor is the original text of another pair with the same instability type and label. We scale its displacement to the norm of the matched displacement. We recompute L25--32 separately and measure recovery with Equation~\eqref{eq:3}. Across all candidates before automated review, mean recovery for matched and mismatched donors is 0.9381 and 0.2867 in the initial pool and 0.9405 and 0.2968 in the expanded pool. Both donors restore every label.

On the 100 selected pairs, scores range from 0.8548 to 0.9709 for matched donors and from $-0.1557$ to 0.7017 for mismatched donors. The matched donor scores higher on every pair.

The following two observations hold simultaneously: the interventions yield identical final labels and different levels of trajectory recovery. The subscripts $\mathrm{same}$ and $\mathrm{mis}$ denote interventions with matched and mismatched donors, respectively. The two displacements have the same norm. We use the reference labels and recovery scores defined above:
\begin{equation}\label{eq:23}
\begin{gathered}
\hat y_{\mathrm{same}}(x_{1,i})=\hat y_{\mathrm{mis}}(x_{1,i})=y_i,\quad i=1,\ldots,100,\\
\bar r_{\mathrm{same}}-\bar r_{\mathrm{mis}}=0.6402>0.
\end{gathered}
\end{equation}

Pilot experiments compare injection layers and displacement strengths. Controls include random directions of equal norm, removal of the projection onto the label direction, and checks on stable pairs. We use these controls to select the location and strength of the late-layer donor intervention and test whether repair depends on a simple shift along the label direction.

\subsection{Component patching}

Each component experiment replaces only the input to the output projection (\texttt{o\_proj}) for one attention head or the input to the down projection (\texttt{down\_proj}) for one MLP group of 1,024 neurons at the classification position. We then recompute downstream outputs. The scan covers all candidate components in L25--32. Most MLP-induced decision changes occur in L32. The MLP groups repair every pair repaired by attention heads; together, the two component types repair 12 pairs, comprising ten sustained reversals and two cases of error amplification. These results support a role for late-layer components in modulating risk readout.

Component patching tests the causal effect of late-layer components on the risk readout. In Figure~\ref{fig:F1}(a), L32H2 and L26H19 yield the largest mean gains, showing that attention heads can directly alter the risk readout.

In Figure~\ref{fig:F1}(b), several groups of MLP neurons at L32 yield high mean gains, indicating a strong, concentrated influence of the final MLP on the risk margin. Together, the results identify late-layer components as sites for bounded interventions on the risk readout.

The component results also distinguish shifts in the margin from changes in the label. Representative components increase the correct-class margin on most examples and correct the final label on a subset of them. Table~\ref{tab:F2} summarizes the mean gains and the number of examples corrected by each representative component.

\begin{table}[!htbp]
\centering
\small
\renewcommand{\arraystretch}{1.25}
\setlength{\tabcolsep}{0pt}
\begin{tabular*}{\linewidth}{@{\extracolsep{\fill}}llrrrr@{}}
\toprule
Type & Component & \colhead{Mean\\gain} & \colhead{Median\\gain} & \colhead{Gain\\$>0.01$} & \colhead{Corrected\\pairs}\\
\midrule
Attention & L32H2  & 0.08195 & 0.08654 & 94/100 & 7/100\\
\addlinespace[.4em]
Attention & L26H19 & 0.07013 & 0.06098 & 89/100 & 6/100\\
\addlinespace[.7em]
MLP & L32G1 & 0.07238 & 0.05321 & 71/100 & 9/100\\
\addlinespace[.4em]
MLP & L32G12 & 0.06959 & 0.05321 & 82/100 & 9/100\\
\bottomrule
\end{tabular*}
\caption{Attention heads and MLP groups with the highest mean gains.}
\label{tab:F2}
\end{table}

Within a batch, the maximum activation change is zero for both non-target components and rows with no intervention. The maximum deviation in the correct-class margin between the zero-intervention condition and individual native inference is approximately \(5.1\times10^{-8}\), well below the 0.01 threshold in Table~\ref{tab:F2}.

\end{document}